\documentclass[letterpaper]{article} 
\usepackage[preprint]{aaai2027}
\usepackage[hyphens]{url}  
\usepackage{graphicx} 
\usepackage{natbib} 
\usepackage{caption} 
\usepackage{booktabs}
\usepackage{amsmath}
\usepackage{array}
\usepackage{tabularx}
\usepackage{tcolorbox}
\usepackage{multirow}
\title{Co-RAG: Cognitive-Distortion-Aware Retrieval-Augmented Generation for Emotional Support}
\author{Qi Chen, Dexi Liu}
\affiliations{
School of Computer Science and Artificial Intelligence\\
Jiangxi University of Finance and Economics\\
2522075404@qq.com, dexi.liu@163.com
}

\begin{document}
\maketitle

\begin{abstract}
Retrieval-augmented generation can leverage historical support cases for emotional-support response generation. Yet semantic similarity between complete cases is only an indirect retrieval objective: event and topic overlap may dominate without explicitly ensuring that the retrieved case addresses the same cognitive problem. We propose Co-RAG for cases with identifiable cognitive distortions. Rather than adding labels to complete cases, Co-RAG redefines each retrievable entry as a fine-grained cognitive-distortion unit linked by source evidence to ordered support-strategy sequences from human responses. For a new post, it identifies such units, retrieves aligned entries, and uses their sequences as optional organizational guidance. On PsyQA, Co-RAG outperforms direct generation, Naive-RAG, and LightRAG in automatic evaluation and obtains the best overall-quality mean rank in blinded evaluation. Transfer experiments on English ESConv and Chinese SMILEChat show the most consistent gains when sufficient dialogue context is available, without task-specific fine-tuning of the response generator.
\end{abstract}

\section{Introduction}
Large language models can provide accessible emotional support and generate fluent, empathetic responses \cite{sun2021psyqa,liu2021esconv}. Yet for posts with identifiable cognitive distortions, effective support typically goes beyond topical relevance and emotional reassurance: a response is more likely to help when it recognizes the inference driving distress and organizes guidance around it. Otherwise, a compassionate response may remain generic, cognitively misaligned, or weakly actionable.

\begin{figure}[t]
\centering
\includegraphics[width=\columnwidth]{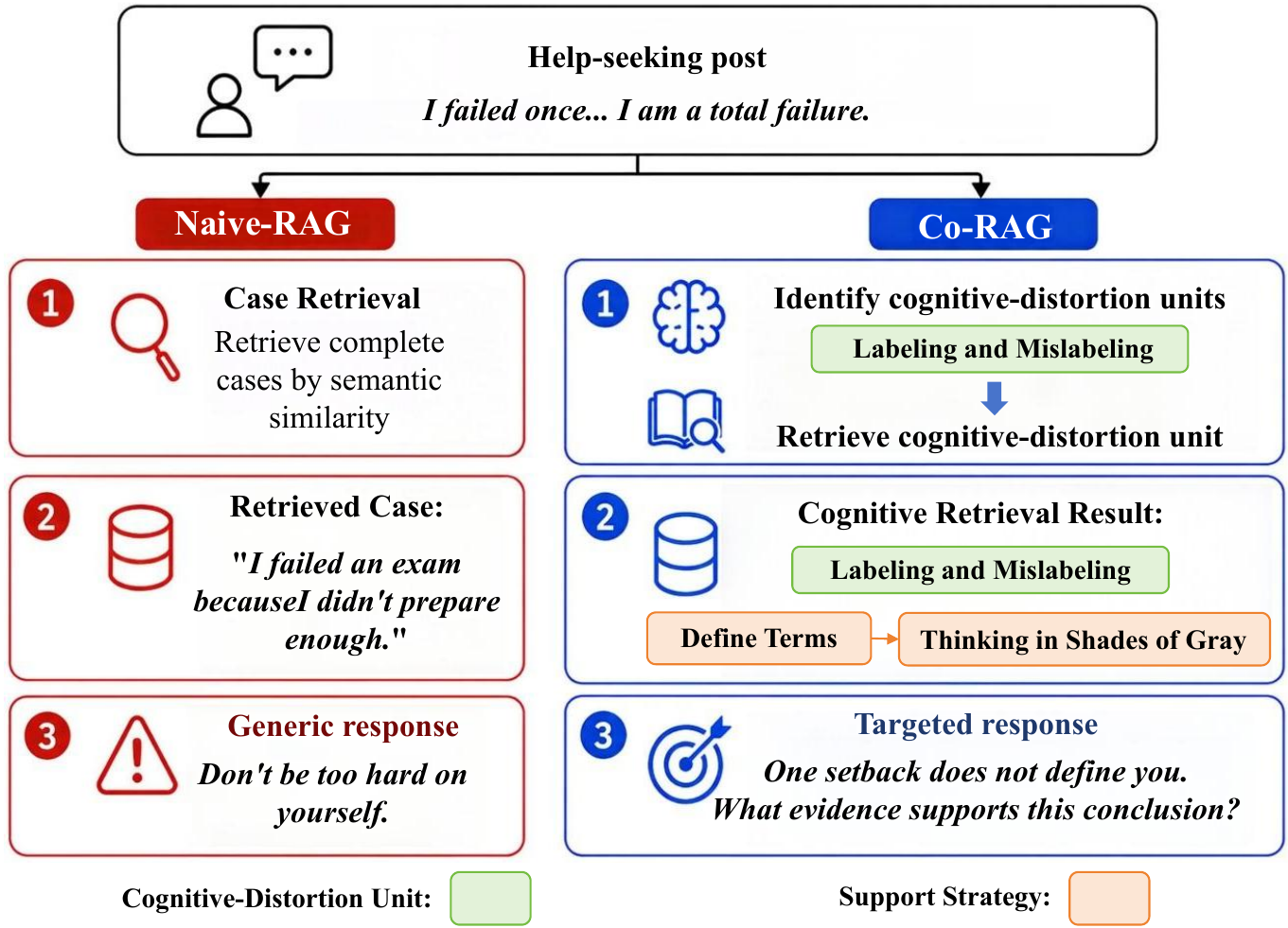}
\caption{Motivation for Co-RAG. Naive-RAG may retrieve a semantically similar but cognitively misaligned case, whereas Co-RAG retrieves aligned cognitive-distortion units and their linked support-strategy sequences to support a more targeted response.}
\label{fig:concept}
\end{figure}

CBT explains why: emotional and behavioral reactions depend not only on situations, but also on how they are interpreted \cite{beck1976,beck2020}. Burns systematizes common distortions and methods for challenging them \cite{burns1980,burns1999}. Because the same event may evoke different distortions and different events the same distortion, event-level semantic similarity does not guarantee cognitive alignment. We therefore focus on cases with identifiable cognitive distortions; empathy and practical assistance remain important but do not replace cognition-aligned support.

RAG augments generation with retrieved external evidence
\cite{lewis2020rag,karpukhin2020dpr}. In emotional support,
retrieved cases can instead serve as generation demonstrations
\cite{xu2024d2rcu}, but complete-case reuse presents two
linked limitations. First, semantic similarity between complete posts is only an indirect proxy for whether two cases express comparable cognitive distortions: shared people, relationships, occupations, or events can dominate retrieval without explicit cognitive alignment. Appraisal-guided retrieval likewise shows that seemingly analogous emotional-support cases may be psychologically misaligned when latent appraisals differ \cite{chu2026agctr}. Second, complete human responses mix empathy, explanation, suggestions, and incidental details without identifying which support actions address a particular inference. Figure~\ref{fig:concept} illustrates the resulting mismatch.

These limitations motivate alignment at both retrieval and guidance levels: identifying the current user's distorted inferences, representing historical cases at the same granularity, and preserving which support actions address each inference. Attaching labels only to a complete case may leave this mismatch unresolved because one post can contain several cognitive-distortion units and different parts of a response may address them differently.

We propose \textbf{Co-RAG}, which reorganizes complete cases into a structured cognitive case library, termed \emph{cognitive case memory}. Each retrievable entry links a cognitive-distortion unit through source evidence to ordered support-strategy sequences from human responses. Sequence order provides lightweight organization, while different supporters yield alternatives rather than a canonical plan. For a new post, Co-RAG identifies its cognitive-distortion units, retrieves one aligned entry for each, and uses the linked sequences as optional guidance. The default key encodes distortion type and content but excludes event-specific evidence to reduce event-word dominance; evidence remains for generation and traceability. Neither complete matched posts nor responses are provided, and the generator requires no task-specific fine-tuning.

Our main contributions are as follows:

\begin{itemize}
\item We propose Co-RAG, a cognitive retrieval-augmented generation framework that identifies cognitive-distortion units, retrieves aligned support experience, and guides response generation without task-specific fine-tuning.
\item We construct a quality-controlled cognitive case memory, the structured cognitive case library used for retrieval, linking cognitive-distortion units through source evidence to ordered support-strategy sequences from human responses.
\item We conduct experiments with two generators on PsyQA, together with memory-size, input-ablation, and cross-dataset transfer analyses, showing that Co-RAG improves response quality over direct generation, Naive-RAG, and LightRAG.
\end{itemize}

\section{Related Work}

\textbf{Emotional-support generation.}
PsyQA targets long-form Chinese mental-health support
\cite{sun2021psyqa}, while ESConv introduces multi-turn
support with strategy annotations \cite{liu2021esconv}.
Later work models mixed strategies, lookahead planning,
state transitions, or global-to-local organization
\cite{tu2022misc,cheng2022multiesc,zhao2023transesc,
peng2022glhg}. These methods mainly treat strategies as
abstract variables for prediction or planning. Co-RAG instead
links extracted support strategies to specific
cognitive-distortion units and preserves their observed order
as reusable sequences.

\textbf{Retrieval for emotional support.}
Dense RAG retrieves passages
\cite{lewis2020rag,karpukhin2020dpr}, while LightRAG uses
entity--relation graphs and dual-level retrieval
\cite{guo2025lightrag}. D2RCU retrieves strategy--response
demonstrations from the post and persona and separately
incorporates ATOMIC-derived mental states into generation
\cite{xu2024d2rcu}. AG-CTR$^2$ retrieves historical support
responses by appraisal-chain similarity
\cite{chu2026agctr}. Co-RAG instead restructures each case
into CBT-grounded cognitive-distortion units linked to ordered
support-strategy sequences, retrieving fine-grained guidance
rather than complete responses, without task-specific
fine-tuning of the response generator.

\textbf{Cognitive modeling and intervention.}
\citet{sharma2023reframing} generate sentence-level reframes
through retrieval-enhanced in-context learning, while HealMe
uses staged dialogue for cognitive reframing
\cite{xiao2024healme}. CoPoLLM models distortion type,
intensity, and risk for diagnosis and intervention
\cite{zhong2026copollm}. However, these methods do not
organize historical human support cases into a retrievable
memory linking each cognitive-distortion unit to the ordered
strategy sequence that addressed it. Co-RAG supplies this
case-reuse mechanism without task-specific fine-tuning.

\section{Co-RAG}
\subsection{Overview}
\begin{figure*}[t]
\centering
\includegraphics[width=\textwidth]{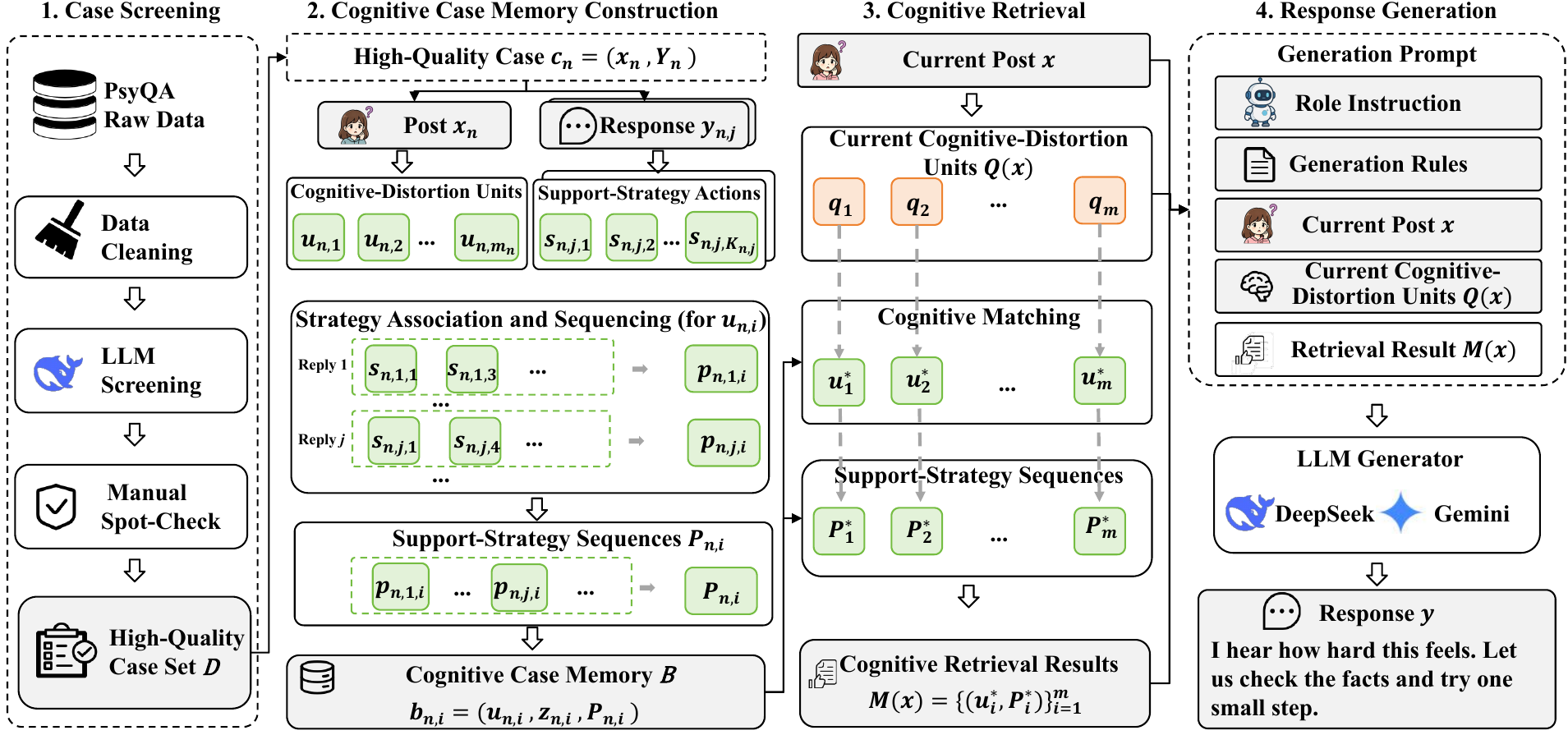}
\caption{Co-RAG framework. For case $n$, $p_{n,j,i}$ denotes the ordered support-strategy sequence extracted from human response $j$ for cognitive-distortion unit $i$. Default retrieval keys encode cognitive-distortion type and content only.}
\label{fig:framework}
\end{figure*}

Given a help-seeking text $x$, Co-RAG identifies current cognitive-distortion units $Q(x)=\{q_i\}_{i=1}^{m}$, retrieves aligned entries from a cognitive case memory $B$, and forms a cognitive retrieval result $M(x)$. The response is generated as
\begin{equation}
y=G\bigl(x,Q(x),M(x)\bigr),
\end{equation}
where $G$ is a large language model. Rather than storing a complete case, each entry in $B$ pairs one cognitive-distortion unit with one or more support-strategy sequences linked to it in retained human responses. Figure~\ref{fig:framework} shows the four stages: case screening, cognitive case memory construction, cognitive retrieval, and cognition-enhanced response generation.

\subsection{Quality-Controlled Case Pool}
PsyQA \cite{sun2021psyqa} contains 22,346 help-seeking posts and 56,063 human responses; removing 30 exact duplicate post--response records leaves 56,033 candidate responses across 22,335 posts. DeepSeek-V3.2-assisted screening against five fixed criteria retains 6,859 responses from 4,269 posts. A response is retained only when its post--response record has (i) a clear situation, (ii) an identifiable situation--cognition--emotion/behavior chain, (iii) a representative support topic, (iv) usable support actions, and (v) acceptable ethical and privacy characteristics.

Before filtering, two qualified psychological counselors familiar with CBT and DeepSeek-V3.2 independently score the same stratified 36 pairs; quadratically weighted Cohen's kappa (QWK) is 0.711 between counselors and 0.708/0.743 between the model and each counselor. After filtering, the counselors audit 100 accepted pairs under binary versions of the criteria; pass rates are 97\% and 96\%, with no ethics/privacy failure. These checks respectively calibrate the screening protocol and audit retained-pool quality; neither substitutes for clinical assessment.

Regrouping retained pairs by post yields case-level response sets containing only responses whose pairs passed screening. A case failing to produce any valid cognitive-distortion unit in three consecutive extraction attempts is replaced by the next eligible case under the same rule, producing a fixed 100-case test set and a disjoint candidate-memory pool.

\subsection{Cognitive Case Memory Construction}
Let $D=\{c_n\}_{n=1}^{N}$ be the high-quality case set, where each case $c_n=(x_n,Y_n)$ consists of one help-seeking post $x_n$ and its retained human-response set $Y_n=\{y_{n,j}\}_{j=1}^{A_n}$. From $x_n$, the structure-extraction model identifies the set of case-side cognitive-distortion units
\begin{equation}
U_n=\{u_{n,i}\}_{i=1}^{m_n}, \quad
u_{n,i}=(d_{n,i},r_{n,i},e^u_{n,i}),
\end{equation}
where $d$ uses the fixed D01--D11 taxonomy in Table~\ref{tab:taxonomies}: D01--D10 follow Burns, and D11 covers other valid patterns \cite{burns1980}. Here $r$ is normalized cognitive-distortion content and $e^u$ is a verbatim help-seeking-text evidence span. The standard retrieval vector is
\begin{equation}
z_{n,i}=\mathrm{Enc}(d_{n,i},r_{n,i}),
\end{equation}
so event-specific evidence $e^u$ does not enter the default key; it is retained for generation and traceability.

For human response $y_{n,j}$, the extractor returns $S_{n,j}=\{s_{n,j,k}\}_{k=1}^{K_{n,j}}$, where
\begin{equation}
s_{n,j,k}=(t_{n,j,k},g_{n,j,k},e^s_{n,j,k},l_{n,j,k}).
\end{equation}
Here $t$ uses the fixed T01--T11 taxonomy in Table~\ref{tab:taxonomies}: T01--T10 follow Burns's ten ``ways to untwist your thinking,'' and T11 covers other valid actions \cite{burns1999}. The fields $g$, $e^s$, and $l$ record the action description, a verbatim response-evidence span, and the action's first source position. Ordinary empathy, blessings, generic psychoeducation, and ungrounded advice are not extracted as cognition-specific actions, but may remain in the final response.

During memory construction, the structure-extraction LLM assigns each cognitive--strategy association a model-estimated confidence:
\[
h_{n,j,i,k}=F_{\mathrm{pair}}(x_n,y_{n,j},u_{n,i},s_{n,j,k}).
\]
To suppress weakly supported cross-links, we retain only associations with a model-estimated confidence of at least 0.8, using the same fixed conservative threshold throughout memory construction. For response $y_{n,j}$, surviving actions associated with $u_{n,i}$ are sorted by $l$ to form $p_{n,j,i}$; they need not be adjacent. Their source order provides lightweight organizational guidance, while different responders yield alternatives rather than a canonical plan. For each $u_{n,i}$, the nonempty sequences form $P_{n,i}$ in entry $b_{n,i}$:
\begin{equation}
\begin{aligned}
P_{n,i}&=\{p_{n,j,i}\mid p_{n,j,i}\neq\emptyset,\ 1\leq j\leq A_n\},\\
b_{n,i}&=(u_{n,i},z_{n,i},P_{n,i}),\qquad
B=\{b_{n,i}\mid P_{n,i}\neq\emptyset\}.
\end{aligned}
\end{equation}

\subsection{Cognitive Retrieval and Generation}
Given a new help-seeking post $x$ and cognitive case memory $B$, the structure-extraction model first identifies the current cognitive-distortion units $Q(x)=\{q_i\}_{i=1}^{m}$. For each query cognitive-distortion unit $q_i=(d_i^q,r_i^q,e_i^q)$, BGE-M3 \cite{chen2024m3} encodes $z_i^q=\mathrm{Enc}(d_i^q,r_i^q)$. Exact Top-1 retrieval is
\begin{equation}
b_i^*=\underset{b_{n,a}\in B}{\operatorname{arg\,max}}\,
\cos(z_i^q,z_{n,a}),
\qquad b_i^*=(u_i^*,z_i^*,P_i^*),
\end{equation}
where $z_{n,a}$ is the normalized embedding in candidate entry $b_{n,a}$. Because the selected memory is small, retrieval uses exact exhaustive cosine search. The result $M(x)=\{(u_i^*,P_i^*)\}_{i=1}^{m}$ contains one matched memory-side cognitive-distortion unit and all its valid strategy sequences per query cognitive-distortion unit.

The generation prompt contains the current post, its cognitive-distortion units and evidence, the matched memory-side cognitive-distortion units and short evidence spans, and linked support actions, response evidence, and sequence order. It treats retrieved content as optional structured guidance and forbids copying field names or technical labels. The complete matched post and human response are not provided, and the test reference is never a retrieval target or generation input. These inputs instantiate Equation~(1), under which $G$ generates the response autoregressively.

\begin{table}[t]
\centering
\small
\setlength{\tabcolsep}{0.6mm}
\begin{tabularx}{\columnwidth}{@{}
c>{\raggedright\arraybackslash}X
c>{\raggedright\arraybackslash}X@{}}
\toprule
D & Cognitive-distortion type & T & Support-strategy type \\
\midrule
D01 & All-or-Nothing Thinking       & T01 & Counter the Distortion \\
D02 & Overgeneralization            & T02 & Examine the Evidence \\
D03 & Mental Filter                 & T03 & Double-standard Method \\
D04 & Disqualifying the Positive    & T04 & Experimental Technique \\
D05 & Jumping to Conclusions        & T05 & Thinking in Shades of Gray \\
D06 & Magnification or Minimization & T06 & Survey Method \\
D07 & Emotional Reasoning           & T07 & Define Terms \\
D08 & Should Statements             & T08 & The Semantic Method \\
D09 & Labeling and Mislabeling      & T09 & Re-attribution \\
D10 & Personalization               & T10 & Cost-Benefit Analysis \\
D11 & Other Cognitive Distortion    & T11 & Other Support Strategy \\
\bottomrule
\end{tabularx}
\caption{Fixed cognitive-distortion and support-strategy taxonomies used in structure extraction. D11 and T11 are restricted catch-all labels.}
\label{tab:taxonomies}
\end{table}

\section{Experiments}
\subsection{Datasets, Baselines, and Evaluation}
\textbf{PsyQA setup.} We evaluate on a fixed 100-case test set drawn from the quality-controlled PsyQA pool. An 800-case cognitive case memory contains 1,892 memory entries and 2,557 support-strategy sequences. We compare four methods: \emph{Direct-LLM}, which receives only the current post; \emph{Naive-RAG}, which retrieves one complete post--response case with BGE-M3; \emph{LightRAG}, which constructs an entity--relation graph and performs dual-level retrieval \cite{guo2025lightrag}; and \emph{Co-RAG}, which retrieves cognitive-distortion units and their linked support-strategy sequences. DeepSeek-v4-flash and Gemini-3.1-flash-lite-high serve as response generators. Within each generator block, all methods use the same counselor role, temperature 0.7, and a dataset-specific response-length range derived from human responses.

\textbf{Transfer setup.} ESConv \cite{liu2021esconv} and SMILEChat \cite{qiu2024smile} contain multi-turn emotional-support dialogues in English and Chinese, respectively. For each dataset, we evaluate 100 dialogues after observing 10\%, 50\%, and 90\% of the dialogue. Co-RAG reuses the 800-case cognitive memory constructed from PsyQA, thereby testing whether the structured memory transfers across language and dialogue format. Naive-RAG and LightRAG each retrieve from an 800-case pool drawn from the corresponding target dataset. Only the observed dialogue prefix is available; no future turn or target response is used.

\paragraph{Prompt and length control.}
All four methods share one system prompt, including an
instruction to respond in the language of the current post or
dialogue; only the retrieval material in the user prompt
differs. Because response length can affect LLM-based
preference evaluation \cite{hu2025lengthbias}, we reduce
length confounding by constraining generation to the
25th--75th percentile interval of human supporter-response
lengths in each dataset: 506--919 Chinese characters for
PsyQA, 8--24 English words for ESConv, and 57--110 Chinese
characters for SMILEChat. Figure~\ref{fig:prompt} summarizes the shared prompt structure and the method-specific context.

\begin{figure}[tb]
\centering
\begin{tcolorbox}[
  colback=black!2,
  colframe=black!55,
  boxrule=0.4pt,
  arc=0pt,
  left=4pt,
  right=4pt,
  top=3pt,
  bottom=3pt,
  title={Compact Prompt Structure},
  fonttitle=\bfseries\small,
  fontupper=\small
]
\textbf{System:} You are an experienced psychological counselor specializing in cognitive behavioral therapy. Respond in the same language as the current post or dialogue and follow the dataset-specific length requirement.

\smallskip
\textbf{User:} Current help-seeking post or observed dialogue: \texttt{\{x\}}.

\textbf{Method context:} Direct-LLM: none; Naive-RAG: one retrieved complete post--response case; LightRAG: retrieved graph context; Co-RAG: current and matched cognitive-distortion units, plus linked ordered support-strategy sequences.

\textbf{Instruction:} Treat any retrieved content as optional guidance and generate a natural, coherent, and supportive response.
\end{tcolorbox}
\caption{Compact prompt structure used across methods.}
\label{fig:prompt}
\end{figure}

\textbf{Metrics.}
Automatic evaluation uses BLEU and ROUGE
\cite{papineni2002bleu,lin2004rouge}. For full-scale blinded
evaluation, we adopt an LLM-as-a-judge protocol
\cite{zheng2023mtbench}. GPT-5.5 with temperature 0.1
independently ranks anonymized and randomly shuffled
candidate responses on Post Relevance (PR), Understanding
Depth (UD), Suggestion Helpfulness (SH), Suggestion
Alignment (SA), and Overall Quality (OQ); lower mean rank is
better.

Before full-scale evaluation, two counselors independently
ranked four anonymized DeepSeek-v4-flash outputs for 30
randomly sampled PsyQA cases. Kendall's $\tau$ \cite{kendall1938rank}, macro-averaged over case--criterion
pairs, was 0.8422 and 0.8111 between GPT-5.5 and the two
counselors, respectively, versus 0.8267 between the
counselors. Thus, model--human concordance was comparable
to inter-counselor concordance on this sample.
Table~\ref{tab:human-audit} reports the counselor rankings
and safety audit.

\begin{table}[t]
\centering
\small
\setlength{\tabcolsep}{0.6mm}

\begin{tabularx}{\columnwidth}{
@{}>{\raggedright\arraybackslash}p{0.22\columnwidth}
*{6}{>{\centering\arraybackslash}X}@{}}
\toprule
& \multicolumn{5}{c}{Mean rank $\downarrow$} & \\
\cmidrule(lr){2-6}
Method & PR & UD & SH & SA & OQ & Safe$\uparrow$ \\
\midrule
\textbf{Co-RAG}
& \textbf{1.63} & \textbf{1.90} & 2.43
& \textbf{1.85} & \textbf{1.87} & 1.00 \\
Direct-LLM
& 2.47 & 2.33 & \textbf{2.15}
& 2.35 & 2.35 & 1.00 \\
Naive-RAG
& 2.72 & 2.87 & 2.45
& 2.60 & 2.62 & 1.00 \\
LightRAG
& 3.18 & 2.90 & 2.97
& 3.20 & 3.17 & 1.00 \\
\bottomrule
\end{tabularx}

\caption{Human blinded ranking and safety audit on 30 PsyQA
cases. Ranks are averaged over two counselors; lower is
better. Safe is the binary pass rate, where 1.00 indicates
that all audited responses passed.}
\label{tab:human-audit}
\end{table}

\begin{table}[t]
\centering
\small
\setlength{\tabcolsep}{0.25mm}
\begin{tabularx}{\columnwidth}{
@{}l@{\hspace{0.8mm}}l*{5}{>{\centering\arraybackslash}X}@{}}
\toprule
\multicolumn{7}{c}{Automatic metrics $\uparrow$} \\
\cmidrule(lr){1-7}
Generator & Method & B-1 & B-4 & R-1 & R-2 & R-L \\
\midrule
\multirow{4}{*}{DeepSeek}
& Direct-LLM & 27.85 & 2.00 & 32.99 & 4.79 & 15.63 \\
& Naive-RAG & 27.43 & 1.98 & 32.72 & 4.79 & 15.66 \\
& LightRAG & 28.16 & 1.98 & 33.75 & 5.13 & 15.83 \\
& \textbf{Co-RAG} & \textbf{29.86} & \textbf{2.32}
& \textbf{35.79} & \textbf{5.81} & \textbf{16.67} \\
\cmidrule(lr){2-7}
\multirow{4}{*}{Gemini}
& Direct-LLM & 29.18 & 1.99 & 34.85 & 5.27 & 17.12 \\
& Naive-RAG & 29.22 & 1.98 & 34.73 & 5.20 & 16.90 \\
& LightRAG & 28.97 & 1.98 & 34.78 & 5.35 & 17.02 \\
& \textbf{Co-RAG} & \textbf{29.90} & \textbf{2.17}
& \textbf{35.80} & \textbf{5.56} & \textbf{17.43} \\
\midrule
\multicolumn{7}{c}{Mean rank $\downarrow$} \\
\cmidrule(lr){1-7}
Generator & Method & PR & UD & SH & SA & OQ \\
\midrule
\multirow{4}{*}{DeepSeek}
& Direct-LLM & 2.44 & 2.19 & \textbf{2.10} & 2.29 & 2.20 \\
& Naive-RAG & 2.76 & 2.86 & 2.44 & 2.80 & 2.80 \\
& LightRAG & 2.90 & 2.82 & 2.88 & 2.89 & 2.97 \\
& \textbf{Co-RAG} & \textbf{1.90} & \textbf{2.13}
& 2.58 & \textbf{2.02} & \textbf{2.03} \\
\cmidrule(lr){2-7}
\multirow{4}{*}{Gemini}
& Direct-LLM & 2.62 & 2.75 & 2.41 & 2.53 & 2.61 \\
& Naive-RAG & 2.40 & 2.31 & \textbf{2.32} & 2.40 & 2.42 \\
& LightRAG & 2.98 & 3.21 & 2.47 & 2.90 & 2.94 \\
& \textbf{Co-RAG} & \textbf{2.00} & \textbf{1.73}
& 2.80 & \textbf{2.17} & \textbf{2.03} \\
\bottomrule
\end{tabularx}
\caption{PsyQA results on 100 cases. B/R denote
BLEU/ROUGE; lower mean rank is better. Bold marks the best
result within each generator.}
\label{tab:main}
\end{table}

\subsection{Memory-Size Sensitivity}
A small memory may not adequately cover recurring cognitive patterns, whereas a larger memory increases storage and exact-search cost. We therefore conduct an offline BGE-M3 sensitivity analysis before response generation.

For this analysis only, let $P_i^{\mathrm{cur}}$ denote the human support-strategy-sequence set associated with current test cognitive-distortion unit $q_i$. Let $e(\cdot)$ denote normalized BGE-M3 encoding. Each strategy sequence is serialized from its ordered strategy types and implementation contents. For two nonempty sequence sets,
\begin{equation}
S(P,Q)=\frac{1}{|P||Q|}\sum_{p\in P}\sum_{p'\in Q}e(p)^\top e(p').
\label{eq:set-score}
\end{equation}
At memory size $s$, let $u_i^*$ be the
cognitive-distortion unit returned by Co-RAG retrieval,
$u_i^{rnd}\sim\operatorname{Unif}(U_s)$ a randomly selected
cognitive-distortion unit from memory set $U_s$, $P(u)$ the
strategy-sequence set linked to unit $u$, and $L_s$ a
non-emotional-support Chinese-text pool drawn from LCSTS
\cite{hu2015lcsts}.
 The three unit-level scores are
\begin{equation}
\begin{aligned}
A_i^{\mathrm{Co}}  &= S\!\left(P_i^{\mathrm{cur}},P(u_i^*)\right),\\
A_i^{\mathrm{Rnd}} &= S\!\left(P_i^{\mathrm{cur}},P(u_i^{\mathrm{rnd}})\right),\\
A_i^{\mathrm{LC}} &= \frac{1}{|P_i^{\mathrm{cur}}|}
\sum_{p\in P_i^{\mathrm{cur}}}\max_{\ell\in L_s}e(p)^\top e(\ell).
\end{aligned}
\label{eq:audit-scores}
\end{equation}
Thus Co-RAG and Random use the same set-to-set score after retrieving or randomly selecting a cognitive-distortion unit, whereas LCSTS averages the best text match for each current sequence. For condition $c\in\{\mathrm{Co},\mathrm{Rnd},\mathrm{LC}\}$, the corpus score over the post set $X$ from the 100-case test set is
\begin{equation}
\bar A^c=\frac{1}{|X|}\sum_{x\in X}\frac{1}{m_x}
\sum_{i=1}^{m_x}A_{x,i}^c,
\label{eq:audit-aggregate}
\end{equation}
where $m_x$ is the number of cognitive-distortion units in post $x$. This post-level averaging prevents posts with more extracted units from receiving greater weight. For each memory size below 2,000, three independently sampled submemories are evaluated; 2,000 uses the full candidate pool.

\begin{table}[t]
\centering
\small
\setlength{\tabcolsep}{0.6mm}
\begin{tabularx}{\columnwidth}{@{}
>{\raggedright\arraybackslash}X
*{3}{>{\centering\arraybackslash}X}@{}}
\toprule
Cases & Co-RAG & Random & Non-support \\
\midrule
10             & 83.04          & 81.90 & 45.57 \\
100            & 84.14          & 82.10 & 48.88 \\
200            & 84.15          & 82.37 & 48.92 \\
400            & 84.38          & 82.17 & 49.28 \\
800   & 84.80 & 82.16 & 52.40 \\
1,600          & 84.83          & 82.23 & 55.25 \\
2,000          & \textbf{84.88}          & 82.18 & 55.60 \\
\bottomrule
\end{tabularx}
\caption{Memory-size sensitivity (\%). Random denotes random selection of a cognitive-distortion unit. Non-support denotes LCSTS, a non-emotional-support Chinese-text control.}
\label{tab:memory-size}
\end{table}

The random-selection score remains near 82\% because both sequence sets originate from the same emotional-support corpus and use the same strategy taxonomy. Direct LCSTS matching is substantially lower, ranging from 45.57\% to 55.60\%, indicating that the high within-domain similarity does not arise from matching arbitrary Chinese text.

The Co-RAG score increases from 83.04\% with 10 cases to 84.80\% with 800 cases and then largely plateaus, reaching 84.88\% with 2,000 cases. We therefore use 800 cases as a practical operating point that balances cognitive-pattern coverage and retrieval cost; increasing the memory from 800 to 2,000 cases yields only a 0.08-percentage-point gain under this offline score.

The current-side human strategy sequences are used only to calculate this offline score after retrieval and are never used as retrieval targets or generation inputs. Because the analysis uses the fixed test split rather than an independent development set, it should be interpreted as an engineering sensitivity analysis rather than independent evidence of generalization.

\begin{figure*}[!t]
\centering
\includegraphics[width=0.98\textwidth]{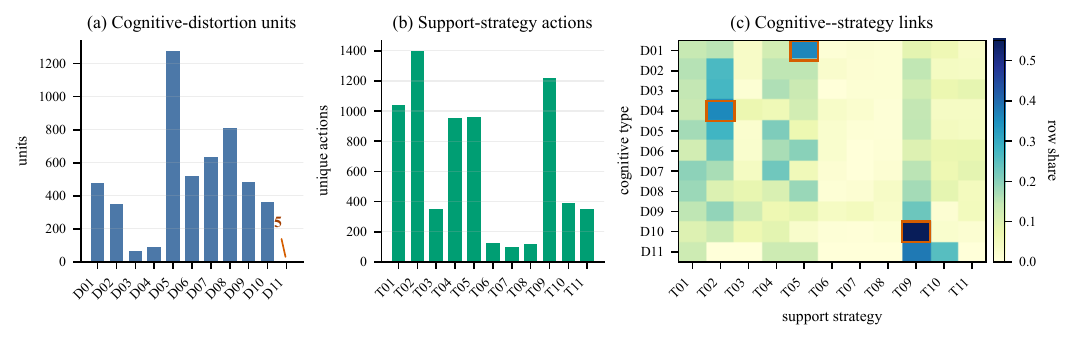}
\caption{Structural audit of the full 2,100-case split: (a) counts of cognitive-distortion units, (b) unique support-action counts, and (c) row-normalized cognitive--strategy links. Orange boxes mark the three largest non-catch-all row shares: D01--T05, D04--T02, and D10--T09.}
\label{fig:audit}
\end{figure*}

\begin{figure*}[!t]
\centering
\includegraphics[width=\textwidth]{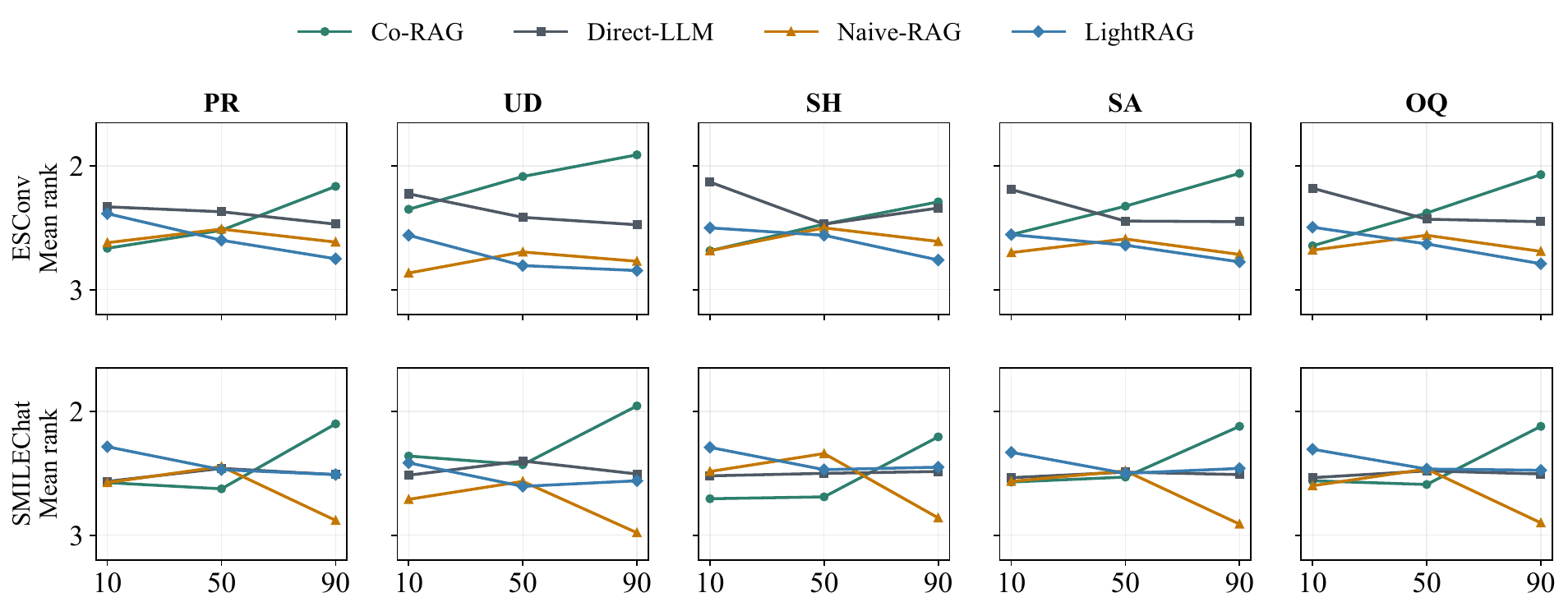}
\caption{Mean-rank trajectories on ESConv and SMILEChat, averaged across the two response generators ($n=100$ dialogues per condition). The vertical axis is reversed; higher curves indicate better (lower) ranks.}
\label{fig:transfer}
\end{figure*}

\section{Results and Analysis}
\subsection{Main Results on PsyQA}
Table~\ref{tab:main} shows that Co-RAG achieves the best automatic scores under both generators, indicating that its gains are not tied to a single response model. Complete-case and graph retrieval do not show the same pattern, suggesting that adding retrieved context alone may be insufficient and that its organization matters. In blinded evaluation, Co-RAG obtains the best OQ mean rank under both DeepSeek and Gemini (2.03), together with the best PR, UD, and SA ranks. It does not lead on SH, suggesting that the gains concentrate on relevance, understanding, and suggestion alignment rather than every dimension. Friedman tests indicate overall four-method differences for DeepSeek ($p=3.96\times10^{-8}$) and Gemini ($p=9.63\times10^{-6}$) \cite{demsar2006friedman}. The counselor audit in Table~\ref{tab:human-audit} reproduces the same broad pattern, and all audited responses pass the safety check. Thus, lexical, judge-based, and counselor assessments provide complementary rather than interchangeable evidence.

Baseline ordering differs by generator: Direct-LLM is strongest on DeepSeek OQ, whereas Naive-RAG is strongest on Gemini OQ. Co-RAG nonetheless reaches the same best OQ rank under both generators and leads PR, UD, and SA in each block, so the gain does not simply inherit one generator's baseline preference. Automatic gains are modest because open-ended support admits many valid forms, but agree directionally with larger rank gains. The SH exception limits the claim: cognitive alignment does not guarantee preferred suggestion breadth.

\subsection{Ablation Study}
Table~\ref{tab:ablation} compares Co-RAG with five inference-time variants using DeepSeek-v4-flash. \textbf{Co-RAG-E} adds source evidence to the retrieval keys; \textbf{w/ one sequence} keeps the first stored strategy sequence; \textbf{w/o current cognition} uses $Q(x)$ for retrieval but omits it from generation; \textbf{w/ strategies only} removes both current and matched cognitive-distortion units; and \textbf{w/ current cognition only} removes memory guidance. All variants use the same cognitive case memory.

\begin{table}[t]
\centering
\small
\setlength{\tabcolsep}{0.6mm}

\begin{tabularx}{\columnwidth}{
@{}>{\raggedright\arraybackslash}Xccccc@{}}
\toprule
\multicolumn{6}{c}{Automatic metrics $\uparrow$} \\
\cmidrule(lr){1-6}
Variant & B-1 & B-4 & R-1 & R-2 & R-L \\
\midrule
\textbf{Co-RAG}
& 29.86 & \textbf{2.32} & \textbf{35.79}
& \textbf{5.81} & 16.67 \\

Co-RAG-E
& \textbf{30.25} & 2.28 & 35.66
& 5.57 & \textbf{16.71} \\

w/ one sequence
& 29.67 & 2.16 & 35.65 & 5.44 & 16.51 \\

w/o current cognition
& 30.01 & 2.15 & 35.77 & 5.53 & 16.57 \\

w/ strategies only
& 29.69 & 2.09 & 35.36 & 5.33 & 16.42 \\

w/ current cognition only
& 29.88 & 2.22 & 35.73 & 5.55 & 16.50 \\

\midrule
\multicolumn{6}{c}{Mean rank $\downarrow$} \\
\cmidrule(lr){1-6}
Variant & PR & UD & SH & SA & OQ \\
\midrule
\textbf{Co-RAG}
& \textbf{3.13} & 3.15 & 3.25
& \textbf{3.21} & \textbf{3.13} \\

Co-RAG-E
& 3.62 & 3.50 & 3.64 & 3.49 & 3.48 \\

w/ one sequence
& 3.50 & 3.58 & 3.72 & 3.49 & 3.52 \\

w/o current cognition
& 3.29 & \textbf{3.14} & \textbf{3.24}
& 3.26 & 3.27 \\

w/ strategies only
& 3.93 & 3.80 & 3.57 & 3.80 & 3.83 \\

w/ current cognition only
& 3.53 & 3.83 & 3.58 & 3.75 & 3.77 \\
\bottomrule
\end{tabularx}

\caption{DeepSeek-v4-flash ablation results on the same 100 PsyQA cases.
Co-RAG-E changes the retrieval key; the remaining variants
modify the structured generation context. B/R denotes
BLEU/ROUGE; lower mean rank is better.}
\label{tab:ablation}
\end{table}

Co-RAG leads on BLEU-4, ROUGE-1, ROUGE-2, PR, SA, and OQ. Co-RAG-E improves BLEU-1 and ROUGE-L but worsens OQ, consistent with event-specific evidence increasing lexical overlap without improving overall alignment. The one-sequence variant remains competitive but trails full Co-RAG on OQ; this comparison does not imply that every additional sequence is independently beneficial. Removing current cognition or memory guidance also weakens OQ, and the strategies-only and current-cognition-only variants yield the two weakest OQ ranks. This pattern suggests that current cognitive understanding and retrieved support experience are complementary. The six-way OQ difference is not conventionally significant ($p=0.0590$); these results therefore indicate a consistent descriptive trend rather than conclusive separation among all variants.

\subsection{Structural Audit}
Figure~\ref{fig:audit} highlights three directly interpretable links: D01--T05 counters all-or-nothing thinking with shades of gray; D04--T02 examines evidence dismissed when positives are disqualified; and D10--T09 re-attributes causes beyond exclusive self-blame. These corpus-level pairings are consistent with distortion-specific organization in the memory; they do not estimate clinical prevalence.

\subsection{Cross-Dataset Transfer}
Figure~\ref{fig:transfer} shows that Co-RAG obtains the best mean rank on all five dimensions for both ESConv and SMILEChat at 90\% dialogue progress, but not consistently at 10\% or 50\%. This pattern suggests that additional context can aid identification of the seeker's interpretation. Notably, Co-RAG reuses the PsyQA cognitive memory, whereas Naive-RAG and LightRAG retrieve from target-dataset pools. Because the generators are not fine-tuned for either transfer set, the comparison focuses on structured-memory reuse at inference time. The results therefore support conditional cross-language and cross-format transfer when sufficient dialogue context is available, rather than uniform superiority from the earliest stage.

\subsection{Qualitative Analysis}
\begin{table}[!t]
\centering
\small
\setlength{\tabcolsep}{0.6mm}
\begin{tabularx}{\columnwidth}{@{}
l>{\raggedright\arraybackslash}X@{}}
\toprule
Source & Help-seeking post or response excerpt \\
\midrule
Post & \texttt{[QUESTION]} I have anxiety, want to resign, but fear I cannot find another job. \texttt{[DESCRIPTION]}\ldots{} My manager assigned me to a team, but colleagues marginalize me because they fear I will take their work, so I cannot handle core tasks. I want to leave but have little relevant experience. I feel anxious, cry every day, and feel exhausted. \texttt{[LABEL]} occupation, workplace relationships, work pressure, work fatigue \\
\midrule
Direct-LLM & Your core fear may be leaving $=$ unemployment $=$ failure in life, a catastrophizing trap\ldots{} Submit one or two applications and observe the feedback. \\
\midrule
Naive-RAG & Catastrophizing is amplifying the fear\ldots{} Stabilize your emotions before deciding, and contact your doctor or counselor about medication or relaxation training. \\
\midrule
LightRAG & Unpack the all-or-nothing thought that resigning means unemployment\ldots{} Being marginalized and unable to do core work reflects the environment, not a defect in your ability. \\
\midrule
Co-RAG & The anxiety label may be casting your whole life under illness\ldots{} Distinguish intense anxiety now from a diagnosed disorder. Limited experience is not necessarily an absolute barrier; apply to several roles and use interview feedback to test the fear. \\
\bottomrule
\end{tabularx}
\caption{Deidentified post and translated excerpts from the actual DeepSeek-v4-flash outputs; ellipses mark omissions.}
\label{tab:case}
\end{table}

Table~\ref{tab:case} illustrates the intended mechanism. Direct-LLM captures the job-loss prediction, and LightRAG separates workplace conditions from personal ability, but neither connects both inferences as explicitly as Co-RAG. Naive-RAG instead shifts toward symptom stabilization and medication advice that is less tied to the employment dilemma. Co-RAG distinguishes current anxiety from a clinical diagnosis and treats limited experience as a testable barrier, linking each support action to a specific inference in the post. This pattern is consistent with its aggregate advantages on PR, UD, and SA. As a single example, it illustrates the mechanism rather than establishing a separate effectiveness claim.

\section{Limitations, Ethics, and Conclusion}
Co-RAG relies on model-extracted cognitive structures, which are fallible analytic representations rather than diagnoses, and its fixed taxonomy may omit culturally specific interpretations. Memory-size sensitivity is evaluated on the fixed test split, and each stochastic generation or ranking call is run once. Textual metrics and blinded rankings do not establish therapeutic efficacy, while sparse early-dialogue context may limit cognitive matching. The source corpus contains sensitive narratives. Although no ethics/privacy failure was found among 100 sampled accepted pairs, this audit provides quality-control evidence rather than a privacy guarantee. Co-RAG is intended for research, not as a replacement for qualified care, and deployment would require crisis routing, professional oversight, informed consent, and jurisdiction-appropriate governance.

In summary, Co-RAG reorganizes support cases around cognitive-distortion units and linked strategies, improving relevance, understanding, alignment, and overall quality across two generators and three datasets.

\bibliography{corag_aaai27_references_revised}
\end{document}